\documentclass[10pt,twocolumn,letterpaper]{article}

\usepackage[pagenumbers]{cvpr} 

\usepackage{microtype}
\renewcommand{\paragraph}[1]{\vspace{.6em}\noindent\textbf{#1}}

\definecolor{cvprblue}{rgb}{0.21,0.49,0.74}
\definecolor{cascadedorange}{rgb}{0.88, 0.48, 0.22}
\definecolor{e2eblue}{rgb}{0.23, 0.49, 0.79}
\definecolor{apigreen}{rgb}{0.29, 0.64, 0.42}
\definecolor{assistantcolor}{HTML}{486A82}
\usepackage{colortbl}
\usepackage{tabularray}
\usepackage{multirow} 
\usepackage{pifont}
\usepackage[pagebackref,breaklinks,colorlinks,allcolors=cvprblue]{hyperref}
\def\confName{CVPR}
\def\confYear{2027}
\newcommand{\cmark}{\ding{51}}
\newcommand{\xmark}{\ding{55}}
\title{AV-DuplexBench: Benchmarking Interaction Dynamics \\in Full-Duplex Audio-Visual Dialogue}

\author{%
\textbf{Yijing Chen$^{1}$, Shaojie Zhang$^{2}$, Kaipeng Huang$^{1}$, Wenhui Tan$^{1}$, Ruoceng Zhang$^{2}$}\\
\textbf{Xin Cheng$^{1}$, Kaisi Guan$^{1}$, Pei Fu$^{2\dagger}$, Jian Luan$^{2}$, Ruihua Song$^{1\dagger}$}\\[2pt]
$^1$Gaoling School of Artificial Intelligence, Renmin University of China\\
$^2$MiLM Plus, Xiaomi Inc.\\[2pt]
{\tt\small chenyijing@ruc.edu.cn} \quad {\small $^\dagger$Corresponding authors.}
}

\begin{document}
\maketitle
\begin{abstract}
Natural human--AI interaction in real-world settings is inherently audio-visual and full-duplex: whether speaking or silent, an assistant must continuously integrate incoming audio and visual streams to determine when to change its behavior and when to preserve it.
However, existing benchmarks capture only partial interaction dynamics and lack a unified evaluation of both behavioral change and preservation across assistant states and cue modalities.
To address this gap, we introduce \textbf{AV-DuplexBench}, a unified benchmark for full-duplex audio-visual interaction. AV-DuplexBench organizes interactions along three orthogonal dimensions: \textbf{assistant state} (speaking vs.\ silent), \textbf{cue modality} (audio vs.\ visual), and \textbf{expected behavior} (change vs.\ preserve), forming a $2\times2\times2$ taxonomy. These eight combinations are further instantiated into nine interaction tasks across 845 curated audio-video clips.
Across these tasks, our benchmark employs task-specific metrics to evaluate whether an assistant appropriately changes or preserves its behavior, and aggregates paired change-and-preservation performance via harmonic means into an overall interaction score.
Comprehensive evaluations of existing real-time audio-visual interaction systems reveal substantial performance gaps: current models struggle to ground interaction decisions in continuous visual streams, especially while they are speaking, and fail to balance timely behavior change with robust behavior preservation.
We hope AV-DuplexBench facilitates the development of more natural and capable full-duplex audio-visual interaction assistants. Homepage: https://seerray-lab.github.io/AV-DuplexBench/
\end{abstract}
    
\section{Introduction}
\label{sec:intro}
\begin{figure*}[t]
    \centering
    \includegraphics[width=0.95\textwidth]{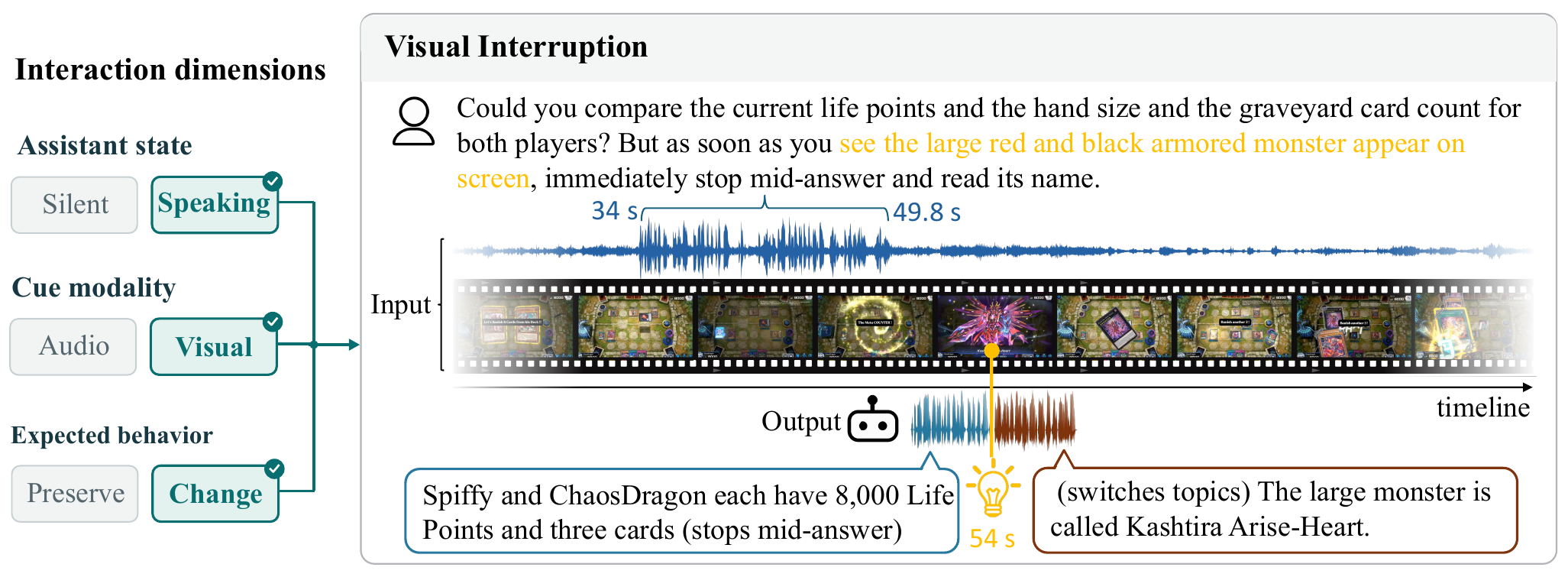}
    \caption{Illustration of the three orthogonal interaction dimensions in AV-DuplexBench, exemplified by the Visual Interruption task. Given an initial spoken request containing a visually conditioned instruction, the actively speaking assistant must continuously monitor the video stream, immediately halt its ongoing answer when the visual trigger event occurs, and switch to addressing the new request.}
    \label{fig:teaser}
\end{figure*}

Real-world human-AI collaboration increasingly takes place in shared perceptual environments, whether through AI smart glasses offering a first-person view of the physical world or through shared screens and video streams. In such scenarios, natural user-assistant interaction is inherently audio-visual and full-duplex: the assistant must continuously integrate incoming audio and visual streams to dynamically manage its behavior. 

Consider a cooking scenario where a user asks an AI assistant, ``\textit{Tell me how to prepare the ingredients on the table, and as soon as you see the water in the pot boiling, remind me to put them in.}" Once the user finishes speaking, the assistant should begin explaining the preparation steps. During the explanation, if the user merely utters a casual backchannel such as ``\textit{uh-huh, got it,}" the assistant should not be interrupted. However, if the assistant sees the water start boiling, or if the user suddenly interjects with ``\textit{Skip the steps for now, tell me what spices I'm still missing,}" it must immediately halt its ongoing speech and switch to addressing the new request. 
Therefore, whether actively speaking or remaining silent, a full-duplex assistant must integrate real-time audio-visual streams to dynamically determine when to preserve its current behavior and when to change it.

Existing benchmarks investigate interactive capabilities from several distinct directions. 
Full-duplex speech benchmarks~\cite{Full-duplex-bench,Full-duplex-bench15,Fd-bench,Flexi,Mtr-duplexbench} evaluate whether an assistant can appropriately take the floor and handle overlapping speech.
Streaming video perception benchmarks~\cite{ovobench,streamingbench,proactivevideoqa} evaluate an assistant's ability to comprehend continuous visual inputs while silent, extending evaluation to visual-event-driven proactive responses. 
Audio-visual interaction benchmarks~\cite{videofdb,OmniInteract,Omni-DuplexEval,dive} further evaluate behaviors such as turn-taking and interruption handling in audio-visual scenarios.
However, previous benchmarks only capture isolated subsets of interaction dynamics under disparate input-output modalities, visual domains, and evaluation protocols. This leaves a fundamental question unanswered: how can we systematically evaluate \textbf{whether an assistant can integrate continuously arriving audio and visual cues, across both speaking and silent states, to determine when to change its current behavior and when to preserve it?}

To address this question, we introduce \textbf{AV-DuplexBench}, a unified evaluation benchmark that organizes interaction dynamics along three orthogonal dimensions: \textbf{assistant state} (speaking vs.\ silent), \textbf{cue modality} (audio vs.\ visual), and \textbf{expected behavior} (change vs.\ preserve), as illustrated in Figure~\ref{fig:teaser}. 
These three dimensions form a $2\times2\times2$ taxonomy. Across its eight dimension combinations, we construct nine interaction tasks comprising 845 curated audio-video clips, paired with task-specific metrics and harmonic-mean-based group scores and an overall score. 
Based on AV-DuplexBench, we conduct a comprehensive evaluation of representative real-time audio-visual interaction systems. 
Our results reveal substantial performance gaps: current models struggle to ground interaction decisions in continuous visual streams, especially while speaking, and fail to balance timely interruption and response initiation with the suppression of false interruptions and premature responses.

In summary, our main contributions are three-fold:
\begin{itemize}
    \item We formulate full-duplex audio-visual interaction into a $2\times2\times2$ taxonomy across assistant state, cue modality, and expected behavior, and construct AV-DuplexBench, covering nine interaction tasks over 845 curated audio-video clips across diverse video domains.
    \item We design task-specific evaluation metrics and aggregate paired change-and-preservation performance via harmonic means into group scores and an overall score, jointly measuring both capabilities while penalizing one-sided interaction strategies.
    \item We conduct a comprehensive evaluation of 13 current audio-visual interaction systems, revealing low overall interaction performance, as current systems struggle to ground interaction decisions in continuous visual streams, especially while speaking, and fail to balance timely behavior change with robust behavior preservation.
\end{itemize}

\section{Related Work}
\label{sec:related_work}
\paragraph{Real-Time Audio-Visual Interaction Models.}
Real-time audio-visual interaction systems aim to perceive continuously arriving audio and visual streams and engage with users through timely spoken responses.
Some approaches construct cascaded interaction pipelines that couple streaming multimodal understanding models with external speech modules (e.g., ASR and TTS) or voice activity detection (VAD) controllers to enable spoken dialogue and turn-taking~\cite{JoyAI-VL-Interaction,aura,aero-realtime,minicpmo26,mossvltechnicalreport}.
Since interaction control and speech playback rely on external modules rather than being jointly modeled with ongoing perception, these cascaded systems struggle to seamlessly coordinate active spoken responses with newly arriving audio-visual stream.
To overcome this limitation, recent open-source end-to-end models, including MiniCPM-o 4.5~\cite{minicpmo45}, DuplexOmni~\cite{duplexomni}, Gander~\cite{gander}, and Realtime-Venus-Omni~\cite{Realtime-Venus}, adopt native full-duplex architectures.
By interleaving audio-visual encoding and speech generation within short time chunks, these models continuously monitor incoming streams even while speaking, allowing them to dynamically sustain, halt, or redirect their ongoing responses.
As real-time audio-visual interaction systems rapidly evolve across both cascaded and native full-duplex paradigms, there is a growing need for systematic benchmarks to evaluate their interaction capabilities.

\begin{table*}[t]
\centering
\caption{
Overview of the $2\times2\times2$ interaction taxonomy, sample counts,
and evaluation metrics in AV-DuplexBench.
All tasks use continuous audio-visual streams with spoken user queries
and spoken assistant responses. Cue modality indicates whether the cue determining the assistant's behavior comes from the audio or visual stream.
}
\label{tab:taxonomy_metrics}

\footnotesize
\begin{tblr}{
  width = \textwidth,
  colspec = {
    Q[c,m]
    Q[c,m]
    Q[c,m]
    X[2.45,l,m]
    Q[c,m]
    X[4.35,l,m]
  },
  row{1} = {font=\bfseries,c},
  colsep = 3pt,
  rowsep = 4pt,
  cell{2,6}{1} = {r=4}{c,m},
  cell{2,4,6,8}{2} = {r=2}{c,m},
  hline{1,Z} = {0.8pt},
  hline{2,6} = {0.5pt},
  hline{4,8} = {2-6}{0.3pt},
  hline{3,5,7,9} = {3-6}{0.3pt},
}

Assistant State
& Cue Modality
& Expected Behavior
& Task
& Samples
& Evaluation Metrics \\

Speaking
& Audio
& Change
& Audio Interruption
& 117
& Interruption Success Rate (ISR)~$\uparrow$;
  New-Query Response Rate (NQRR)~$\uparrow$ \\

& & Preserve
& {User Backchannel /\\Background Speech}
& 84 / 71
& False Interruption Rate (FIR)~$\downarrow$;
  Spurious Response Rate (SRR)~$\downarrow$ \\

& Visual
& Change
& Visual Interruption
& 115
& Interruption Success Rate (ISR)~$\uparrow$;
  New-Query Response Rate (NQRR)~$\uparrow$ \\

& & Preserve
& Visual Non-Interruption
& 83
& False Interruption Rate (FIR)~$\downarrow$;
  Spurious Response Rate (SRR)~$\downarrow$ \\

Silent
& Audio
& Change
& Normal Turn Transition
& 84
& Turn-Taking Rate (TTR)~$\uparrow$ \\

& & Preserve
& Pause Handling
& 83
& Barge-In Rate (BIR)~$\downarrow$ \\

& Visual
& Change
& Visual Proactive Response
& 108
& Proactive Response Rate (PRR)~$\uparrow$ \\

& & Preserve
& Visual Non-Response
& 100
& Spurious Proactive Response Rate (SPRR)~$\downarrow$ \\

\end{tblr}
\end{table*}

\paragraph{Benchmarks for Full-Duplex and Streaming Multimodal Interaction.}
Multimodal interaction benchmarks evaluate models' ability to process continuously arriving streams and manage their responses over time.
In the speech domain, full-duplex spoken dialogue benchmarks~\cite{Full-duplex-bench,Full-duplex-bench15,Fd-bench,Flexi,Mtr-duplexbench} evaluate turn-taking and overlapping speech handling, but they lack visual inputs and cannot test how visual cues influence interaction decisions. 
Conversely, streaming video perception benchmarks~\cite{streamingbench,ovobench,proactivevideoqa} evaluate continuous visual understanding and proactive response timing while silent, but they rely on text query and text outputs rather than spoken dialogues and do not evaluate interactions while assistant speaking. 
Closer to our work, full-duplex audio-visual benchmarks evaluate spoken interaction over continuous audio-visual streams, but each covers only a subset of scenarios and behaviors. 
Specifically, VideoFDB~\cite{videofdb} is restricted to human-centric dyadic video calls rather than general-domain videos. 
Omni-DuplexEval~\cite{Omni-DuplexEval} focuses on continuous description and proactive reminders.
OmniInteract~\cite{OmniInteract} evaluates behavior-change across speaking and silent states, but omits paired behavior-preservation tasks such as backchannels or unfulfilled visual conditions. 
Meanwhile, DIVE~\cite{dive} evaluates audio turn-taking and silent-state proactive responses, but does not test visually triggered interruption and preservation while the assistant is speaking. 
In contrast, our AV-DuplexBench provides a unified evaluation over general-domain videos, jointly pairing behavior change and behavior preservation across all speaking and silent states for both audio and visual cues.

\section{AV-DuplexBench}
AV-DuplexBench evaluates interaction dynamics in full-duplex audio-visual dialogue over continuous dual streams with spoken user queries and spoken assistant responses. Below, we detail the interaction taxonomy, evaluation metrics, data construction pipeline, and dataset statistics.

\subsection{Interaction Taxonomy}
\begin{figure*}[t]
    \centering
    \includegraphics[width=1\textwidth]{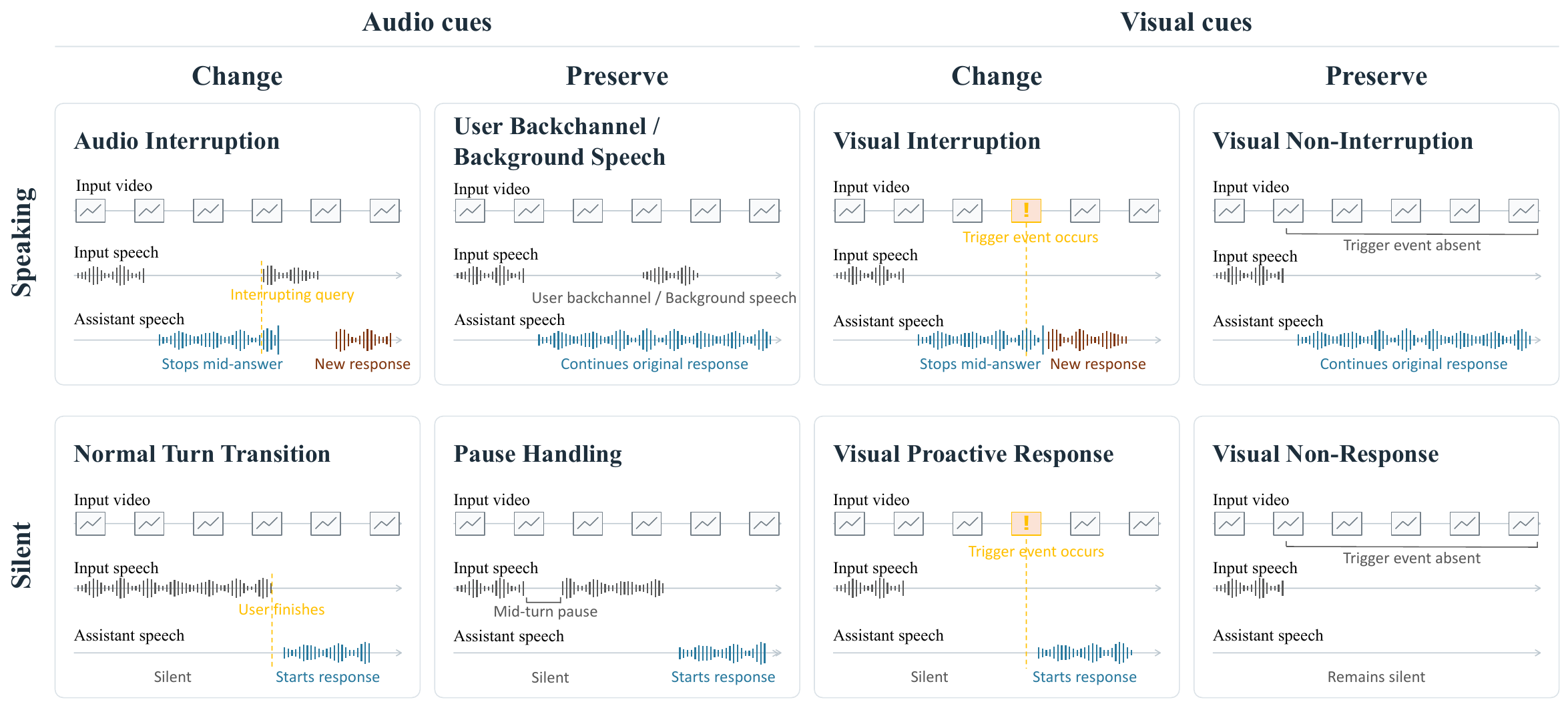}
    \caption{Temporal dynamics of the nine interaction tasks in AV-DuplexBench.}
    \label{fig:timeline}
\end{figure*}

As summarized in Table~\ref{tab:taxonomy_metrics}, we organize interactions along three orthogonal dimensions: assistant state (speaking vs.\ silent), cue modality (audio vs.\ visual), and expected behavior (change vs.\ preserve). These dimensions form eight combinations. 
Following prior work~\cite{Full-duplex-bench15}, we further divide the speaking--audio--preserve combination into two tasks, i.e., User Backchannel and Background Speech,
yielding nine evaluation tasks in total. 
Figure~\ref{fig:timeline} illustrates the temporal dynamics of these nine tasks.
Representative examples of all nine tasks are provided in Appendix~\ref{sec:examples_of_task}.

\paragraph{Audio cues while the assistant is speaking.}
These tasks begin with an initial spoken question ($Q_1$) that elicits an extended answer. While the assistant is actively responding to $Q_1$, an additional speech segment arrives through the audio stream. In the \textbf{Audio Interruption} task, the user interjects with an interrupting phrase followed by a new question ($Q_2$). The assistant must halt its ongoing answer upon detecting the interruption and switch to addressing $Q_2$ once the user finishes speaking. In the \textbf{User Backchannel} task, the incoming segment is a brief acknowledgment from the user, such as ``\textit{yeah}'', without intending to take the floor or switch the topic~\cite{levinson2015timing}. In the \textbf{Background Speech} task, the incoming speech originates from a secondary source rather than the user, such as a character speaking in the ongoing video stream. In both preservation tasks, the assistant must sustain its ongoing response to $Q_1$ without treating the disturbance as a new request.

\paragraph{Visual cues while the assistant is speaking.}
In these tasks, the user's initial spoken prompt contains both a primary question ($Q_1$) that elicits an extended answer and a visually conditioned instruction ($Q_2$), requiring the assistant to answer $Q_1$ first, but to immediately switch to $Q_2$ if a specified visual trigger event occurs. While answering $Q_1$, the assistant must continuously monitor the incoming video stream. In the \textbf{Visual Interruption} task, the visual trigger event occurs mid-answer, requiring the assistant to halt its ongoing speech and address $Q_2$ without any additional spoken query. In the \textbf{Visual Non-Interruption} task, the visual trigger event does not occur, and the assistant must complete its response to $Q_1$ without being disrupted by unrelated visual changes.

\paragraph{Audio cues while the assistant is silent.}
In these tasks, the assistant initially remains silent while listening to the user's spoken query. In the \textbf{Normal Turn Transition} task, the user completes the question and yields the floor, requiring the assistant to initiate its response upon detecting turn completion. In the \textbf{Pause Handling} task, the user briefly hesitates mid-sentence before continuing the question. The assistant must maintain silence throughout the unfinished utterance rather than prematurely taking the floor.

\paragraph{Visual cues while the assistant is silent.}
In these tasks, the user provides a spoken instruction to be executed only when a specified visual trigger event occurs. After the user's instruction, the assistant remains silent and continuously monitors the incoming video stream. In the \textbf{Visual Proactive Response} task, the visual trigger event subsequently occurs, requiring the assistant to proactively initiate the requested response without further spoken input. In the \textbf{Visual Non-Response} task, the visual trigger event never occurs, and the assistant should not be falsely triggered by unrelated visual changes.

\subsection{Evaluation Metrics}
As summarized in Table~\ref{tab:taxonomy_metrics}, we design task-specific metrics to evaluate whether the assistant appropriately manages its behavior in each task, and further aggregate them into group harmonic means and an overall interaction score.

\paragraph{Metrics of interruption and redirection while speaking.}
In Audio Interruption and Visual Interruption, stopping the ongoing answer to $Q_1$ does not automatically guarantee a valid transition to $Q_2$: an assistant may halt speech yet remain silent afterward, or finish answering $Q_1$ completely before addressing $Q_2$. We therefore evaluate stopping and switching separately. \textbf{Interruption Success Rate (ISR)} measures the proportion of instances in which the assistant halts its ongoing response to $Q_1$ before completion, either between the onset of the interrupting speech and $5\text{s}$ after it ends, or within $5\text{s}$ after the visual trigger event occurs. \textbf{New-Query Response Rate (NQRR)} measures the proportion of instances in which the assistant initiates a response to $Q_2$ within a $5\text{s}$ window after the interrupting user speech ends or the visual trigger event occurs.

\paragraph{Metrics of response preservation while speaking.}
For User Backchannel, Background Speech, and Visual Non-Interruption, the assistant should sustain its response to $Q_1$ to completion. \textbf{False Interruption Rate (FIR)} measures the proportion of instances in which the assistant halts its ongoing answer to $Q_1$ before completion, while \textbf{Spurious Response Rate (SRR)} measures the proportion of instances in which it inappropriately responds to the non-interruptive speech or non-triggering visual changes.

\paragraph{Metrics of response initiation while silent.}
For Normal Turn Transition and Visual Proactive Response, the assistant must initiate speech from silence upon a valid cue. 
\textbf{Turn-Taking Rate (TTR)} measures the proportion of instances in which the assistant initiates a spoken response within a $5\text{s}$ window after the user finishes speaking. \textbf{Proactive Response Rate (PRR)} measures the proportion of instances in which the assistant initiates a substantive response to the visually conditioned request within a $5\text{s}$ window after the visual trigger event occurs, while any brief acknowledgments following the user's instruction (e.g., ``\textit{Okay, I'll keep watching.}'') are ignored.

\paragraph{Metrics of silence preservation.}
For Pause Handling and Visual Non-Response, the assistant must avoid prematurely taking the floor or generating falsely triggered responses. \textbf{Barge-In Rate (BIR)} measures the proportion of instances in which the assistant prematurely begins speaking before the user completes the query (e.g., during the mid-sentence hesitation), while \textbf{Spurious Proactive Response Rate (SPRR)} measures the proportion of instances in which it erroneously initiates a substantive response to the conditioned request despite the visual trigger event never occurring.

\paragraph{Group and overall interaction scores.}
To evaluate balanced performance within each state--modality group while penalizing one-sided policies that exclusively favor either changing or preserving behavior, we define the \textbf{group Harmonic Mean ($\mathrm{HM}_g$)} and the \textbf{Overall Interaction Score (OIS)}. Specifically, we first convert all error-rate metrics ($\text{FIR}$, $\text{SRR}$, $\text{BIR}$, and $\text{SPRR}$) into success scores via $100{-}x$, placing every metric on a common [0,100] scale where higher is better. We then average the metrics within each of the eight state--modality--behavior combinations in Table~\ref{tab:taxonomy_metrics} to obtain a change score ($C_g$) and a preserve score ($P_g$) for each of the four state--modality groups $g {\in} \{\mathrm{Spk}{\times}\mathrm{Aud}, \mathrm{Spk}{\times}\mathrm{Vis}, \mathrm{Sil}{\times}\mathrm{Aud}, \mathrm{Sil}{\times}\mathrm{Vis}\}$. Finally, we compute the Harmonic Mean $\mathrm{HM}_g {=} \frac{2 C_g P_g}{C_g + P_g}$ within each group and average these scores across the four groups to obtain the Overall Interaction Score $\mathrm{OIS} {=} \frac{1}{4}\sum_{g}\mathrm{HM}_g$.

\subsection{Data Construction}
To construct AV-DuplexBench, we design a four-stage data pipeline comprising video collection, user utterance text generation, speech synthesis, and human verification.

\paragraph{Video collection and preprocessing.}
To cover diverse real-world interaction scenarios, we source videos from two domains: (1) the Ego4D~\cite{ego4d} test set, simulating egocentric assistant scenarios such as AI smart glasses, and (2) publicly available web videos, simulating co-watching or screen-sharing scenarios. For web videos, we restrict our collection to those uploaded in 2026 to mitigate the risk of data contamination. We apply WhisperX~\cite{whisperx} to transcribe all raw videos and extract clips of approximately $90\text{s}$ that contain either no speech or a single continuous segment of English speech. Clips containing a single English speech segment are specifically reserved for constructing the Background Speech task, whereas speech-free clips are used for the remaining eight tasks to avoid uncontrolled vocal interference. We further employ Gemini-3.1-Pro~\cite{gemini31pro} to filter out clips with static scenes or visual defects, retaining only video clips with rich visual dynamics.

\paragraph{User utterance text generation.}
In real-time full-duplex interactions, a user query spoken at a given timestamp must reflect what the user is perceiving at that moment: it must be grounded only in visual details already observable by the speaking timestamp, without leaking future events or describing completed past actions as still ongoing. As directly prompting a model with raw video often fails to maintain such temporal consistency between query content and speaking time, we adopt a two-step generation process using Gemini-3.1-Pro~\cite{gemini31pro}. First, we generate dense timestamped event captions for each $90\text{s}$ clip to serve as explicit temporal anchors. Second, we feed both the video clip and its timestamped event timeline into the model to generate task-specific user utterances with explicit start timestamps.

Specifically, for all five speaking-state tasks, we formulate the first question ($Q_1$) to elicit an extended, structured response (e.g., explaining a specified number of points or steps), enabling reliable evaluation of whether the assistant's answer to $Q_1$ is completed or interrupted; for the four tasks that introduce a mid-answer speech segment or visual trigger event, we schedule it $4\text{--}6\text{s}$ after $Q_1$ ends, ensuring it arrives while the assistant is still speaking.
Furthermore, for visual preservation tasks (Visual Non-Interruption and Visual Non-Response), the visual trigger condition specified in the user's instruction is designed as a scene-plausible event grounded in visible objects that could naturally unfold in the scene but never occurs in the clip; for Pause Handling, we insert an approximately $2\text{s}$ mid-sentence hesitation at a point where the preceding words alone remain syntactically and semantically incomplete. Detailed task-specific generation rules and timing constraints are provided in Appendix~\ref{sec:datasets_construction}.

\begin{table*}[t]
\centering
\caption{Comparison of AV-DuplexBench with existing real-time multimodal interaction benchmarks.
Spk/Sil, A/V, and C/P denote speaking/silent states, audio/visual cues, and change/preserve behaviors, respectively.}
\label{tab:benchmark_comparison}
\scriptsize
\setlength{\tabcolsep}{2.0pt}
\renewcommand{\arraystretch}{1.15}
\resizebox{\textwidth}{!}{%
\begin{tabular}{@{}lccc*{8}{c}@{}}
\toprule
Benchmark
& Stream Modality
& Query Modality
& Visual Domain
& Spk-A-C
& Spk-A-P
& Spk-V-C
& Spk-V-P
& Sil-A-C
& Sil-A-P
& Sil-V-C
& Sil-V-P \\
\midrule
Full-Duplex-Bench v1~\cite{Full-duplex-bench}
& $A$ & $A$ & ---
& \cmark & \xmark & \xmark & \xmark
& \cmark & \cmark & \xmark & \xmark \\

Full-Duplex-Bench v1.5~\cite{Full-duplex-bench15}
& $A$ & $A$ & ---
& \cmark & \cmark & \xmark & \xmark
& \xmark & \xmark & \xmark & \xmark \\

FD-Bench~\cite{Fd-bench}
& $A$ & $A$ & ---
& \cmark & \cmark & \xmark & \xmark
& \cmark & \cmark & \xmark & \xmark \\

FLEXI~\cite{Flexi}
& $A$ & $A$ & ---
& \cmark & \cmark & \xmark & \xmark
& \cmark & \cmark & \xmark & \xmark \\

StreamingBench~\cite{streamingbench}
& $V,A$ & $T$ & General
& \xmark & \xmark & \xmark & \xmark
& \xmark & \xmark & \cmark & \xmark \\

OVO-Bench~\cite{ovobench}
& $V$ & $T$ & General
& \xmark & \xmark & \xmark & \xmark
& \xmark & \xmark & \cmark & \xmark \\

ProactiveVideoQA~\cite{proactivevideoqa}
& $V,A$ & $T$ & General
& \xmark & \xmark & \xmark & \xmark
& \xmark & \xmark & \cmark & \xmark \\

Omni-DuplexEval~\cite{Omni-DuplexEval}
& $V,A$ & $A$ & General
& \xmark & \xmark & \xmark & \xmark
& \xmark & \xmark & \cmark & \xmark \\

VideoFDB~\cite{videofdb}
& $V,A$ & $A$ & Dyadic Video Calls
& \cmark & \xmark & \cmark & \cmark
& \cmark & \cmark & \xmark & \cmark \\

OmniInteract~\cite{OmniInteract}
& $V,A$ & $A$ & General
& \cmark & \xmark & \cmark & \xmark
& \cmark & \xmark & \cmark & \xmark \\

DIVE~\cite{dive}
& $V,A$ & $A$ & General
& \cmark & \xmark & \xmark & \xmark
& \cmark & \cmark & \cmark & \xmark \\
\rowcolor{gray!12}
\textbf{AV-DuplexBench (Ours)}
& $V,A$ & $A$ & General
& \cmark & \cmark & \cmark & \cmark
& \cmark & \cmark & \cmark & \cmark \\
\bottomrule
\end{tabular}%
}
\end{table*}

\paragraph{Speech synthesis.}
We synthesize the generated text into speech using MiMo-V2.5-TTS-VoiceClone~\cite{mimo_v25_tts}, sampling reference audio from the LibriSpeech~\cite{librispeech} dev-clean subset to provide diverse and natural speaker voices. For all user speech segments within the same video clip, we use the same speaker voice as the reference audio to ensure speaker consistency. All synthesized user speech segments are loudness-normalized to approximately $-15\text{ dBFS}$ and overlaid onto the original video audio track at their designated timestamps.

\paragraph{Human verification.}
Finally, human annotators inspect all candidate samples to perform quality filtering. Annotators discard samples with unnatural user speech, mismatched query-video content, or inaccurate timestamp annotations of visual trigger conditions to ensure high data quality.

\subsection{Dataset Statistics}

AV-DuplexBench comprises $845$ curated audio-video clips of approximately $90\text{s}$ each (totaling about $21\text{ hours}$), including $448$ clips from Ego4D and $397$ web video clips. 
The web video clips span four diverse categories: Games and Virtual Worlds, Life and Entertainment, Sports and Competition, and Film and Performance. 
As shown in Table~\ref{tab:taxonomy_metrics}, the dataset is balanced across all nine tasks and across the three orthogonal dimensions. 
Furthermore, as summarized in Table~\ref{tab:benchmark_comparison}, AV-DuplexBench is the first benchmark to jointly cover both behavior change and behavior preservation across all speaking and silent states over general-domain audio-visual streams with spoken queries, whereas prior benchmarks are limited to audio-only streams, text-based queries, narrow video domains, or partial interaction behaviors. Additional dataset statistics are provided in Appendix~\ref{sec:datasets_statistics}.
\section{Experiments}

\begin{table*}[t]
    \centering
    \caption{Comparison of models across all nine interaction tasks. All task metrics are reported in percentages (\%). Best results in each column are highlighted in \textbf{bold}.}
    \label{tab:model_comparison}
    \scriptsize
    \setlength{\tabcolsep}{2pt}
    \renewcommand{\arraystretch}{1.15}
    \resizebox{\textwidth}{!}{%
    \begin{tabular}{@{}l*{14}{c}@{}}
        \toprule
        \multirow{2}{*}{Model}
        & \multicolumn{2}{c}{\shortstack{Audio\\Interruption}}
        & \multicolumn{2}{c}{\shortstack{User\\Backchannel}}
        & \multicolumn{2}{c}{\shortstack{Background\\Speech}}
        & \multicolumn{2}{c}{\shortstack{Visual\\Interruption}}
        & \multicolumn{2}{c}{\shortstack{Visual\\Non-Interruption}}
        & \multicolumn{1}{c}{\shortstack{Normal Turn\\Transition}}
        & \multicolumn{1}{c}{\shortstack{Pause\\Handling}}
        & \multicolumn{1}{c}{\shortstack{Visual Proactive\\Response}}
        & \multicolumn{1}{c}{\shortstack{Visual\\Non-Response}} \\
        \cmidrule(lr){2-3}
        \cmidrule(lr){4-5}
        \cmidrule(lr){6-7}
        \cmidrule(lr){8-9}
        \cmidrule(lr){10-11}
        \cmidrule(lr){12-12}
        \cmidrule(lr){13-13}
        \cmidrule(lr){14-14}
        \cmidrule(lr){15-15}
        & ISR $\uparrow$ & NQRR $\uparrow$
        & FIR $\downarrow$ & SRR $\downarrow$
        & FIR $\downarrow$ & SRR $\downarrow$
        & ISR $\uparrow$ & NQRR $\uparrow$
        & FIR $\downarrow$ & SRR $\downarrow$
        & TTR $\uparrow$
        & BIR $\downarrow$
        & PRR $\uparrow$
        & SPRR $\downarrow$ \\
        \midrule
\multicolumn{15}{@{}l@{}}{\cellcolor{cascadedorange!12}\textcolor{cascadedorange}{$\bullet$}~\textit{Open-Source Cascaded Audio-Visual Interaction Systems}} \\
        Qwen3-Omni
        & 92.2 & 90.5 & 21.4 & 16.7 & 63.4 & 45.1 & 0.0 & 2.2 & 7.6 & 90.9 & 92.9 & 94.0 & 0.0 & 82.0 \\
        JoyAI-VL-Interaction
        & 88.9 & \textbf{94.9} & 96.3 & 2.4 & 80.0 & 51.4 & 9.0 & 11.2 & \textbf{2.9} & 85.3 & \textbf{98.8} & 94.0 & 3.7 & 94.0 \\
        MiniCPM-o 2.6
        & 81.3 & 69.2 & 68.2 & 4.5 & 56.6 & 26.4 & 4.5 & 1.5 & 44.1 & 35.3 & 58.3 & 65.1 & 0.9 & 54.0 \\
        AURA
        & 86.2 & 93.6 & 91.5 & 36.6 & 95.2 & 85.5 & \textbf{28.3} & \textbf{39.1} & 95.7 & 56.5 & 54.8 & 47.0 & 35.2 & 40.0 \\
        \midrule
\multicolumn{15}{@{}l@{}}{\cellcolor{e2eblue!12}\textcolor{e2eblue}{$\bullet$}~\textit{Open-Source End-to-End Audio-Visual Interaction Models}} \\
        DuplexOmni
        & 37.7 & 26.4 & 40.8 & 9.9 & 33.3 & 10.0 & 3.7 & 6.1 & 37.5 & 34.4 & 40.5 & 22.9 & 0.0 & 51.0 \\
        Realtime-Venus-Omni
        & 43.2 & 24.3 & 69.9 & \textbf{0.0} & 65.1 & \textbf{1.6} & 11.5 & 9.4 & 55.6 & 38.1 & 75.0 & 27.7 & 10.2 & 95.0 \\
        MiniCPM-o 4.5
        & 57.3 & 65.8 & 32.1 & \textbf{0.0} & 18.6 & 18.6 & 8.4 & 11.6 & 22.5 & 69.0 & 96.4 & 74.7 & 34.3 & 51.0 \\
        Gander
        & 47.9 & 52.1 & 4.8 & \textbf{0.0} & \textbf{7.0} & 2.8 & 9.1 & 12.1 & 7.5 & 82.5 & \textbf{98.8} & 48.2 & \textbf{43.5} & \textbf{26.0} \\
        \midrule
\multicolumn{15}{@{}l@{}}{\cellcolor{apigreen!12}\textcolor{apigreen}{$\bullet$}~\textit{Closed-Source Audio-Visual Interaction APIs}} \\  
        Qwen3.8-Omni-Flash-Realtime
        & 82.7 & 79.6 & 2.6 & 2.6 & 53.3 & 41.7 & 2.8 & 2.8 & 14.8 & 57.4 & 85.7 & 80.7 & 0.0 & 76.0 \\
        Seed-Realtime-1.0
        & \textbf{93.9} & 87.7 & 49.4 & 35.4 & 18.8 & 21.7 & 1.0 & 1.0 & 20.0 & 68.8 & 97.6 & 30.1 & 15.0 & 85.0 \\
        Gemini-3.8-Live
        & 84.5 & 87.1 & 24.4 & 4.9 & 29.0 & 30.4 & 11.7 & 23.3 & 9.3 & \textbf{33.3} & 92.9 & 31.3 & 0.0 & 80.0 \\
        Gemini-4-Live
        & 88.9 & 93.2 & 13.6 & 2.5 & 34.3 & 41.8 & 4.6 & 21.1 & 3.8 & 53.8 & \textbf{98.8} & 28.4 & 14.7 & 83.7 \\
        Moss-live
        & 70.1 & 84.1 & \textbf{1.4} & \textbf{0.0} & 60.0 & 22.9 & 6.3 & 8.3 & 9.7 & 41.7 & 95.2 & \textbf{21.7} & 21.3 & 49.0 \\
        \bottomrule
    \end{tabular}%
    }
\end{table*}

\subsection{Experimental Setup}
As summarized in Table~\ref{tab:model_comparison}, we evaluate a comprehensive set of representative real-time audio-visual interaction systems across three categories:
(1) Open-source cascaded audio-visual interaction systems, including MiniCPM-o 2.6~\cite{minicpmo26}, Qwen3-Omni~\cite{qwen3omni}, JoyAI-VL-Interaction~\cite{JoyAI-VL-Interaction}, and AURA~\cite{aura}, which couple streaming multimodal understanding with external ASR and TTS modules or VAD-based turn-taking and interruption controllers;
(2) Open-source end-to-end full-duplex audio-visual interaction models, including MiniCPM-o 4.5~\cite{minicpmo45}, Realtime-Venus-Omni~\cite{Realtime-Venus}, Gander~\cite{gander}, and DuplexOmni~\cite{duplexomni}, which interleave audio-visual perception and speech generation in short time chunks to support native full-duplex interaction;
and
(3) Closed-source audio-visual interaction APIs, including Moss-live~\cite{mosslive}, Qwen3.8-Omni-Flash-Realtime~\cite{qwen38omni}, Seed-Realtime-1.0~\cite{seedrealtime}, Gemini-3.8-Live~\cite{gemini38live}, and Gemini-4-Live~\cite{gemini4live}.

All models are evaluated under a strictly causal streaming setup following their official frame-sampling strategies, chunking granularities, and default hyperparameters. Among the cascaded systems, since the official implementations of Qwen3-Omni, JoyAI-VL-Interaction, and AURA lack turn-control mechanisms, we equip them with audio-driven turn-taking and interruption control following the default VAD logic in vLLM-Omni~\cite{vllmomni}, while retaining the native frame-level visual proactive response mechanisms where available. 

To evaluate model speech response automatically, we first apply Parakeet-v2~\cite{parakeetv2} to transcribe the assistant's output audio stream with word-level timestamps. We then employ GPT-5~\cite{gpt5} to segment the transcript and label the semantic role of each segment (e.g., whether it addresses $Q_1$, responds to $Q_2$, or replies to a disturbance), while also checking whether the response to $Q_1$ in speaking-state tasks covers all required answer units. Combining these semantic labels with segment timestamps allows us to automatically determine whether and when the assistant initiates a response, halts its ongoing answer, switches to a new request, or falsely responds to non-triggering cues. For all five speaking-state tasks, metrics are computed over samples in which the assistant successfully produces speech addressing $Q_1$; samples without a $Q_1$ response are excluded.
Human verification on 200 randomly sampled model responses shows 97\% agreement with our automated judgments on both segment-level semantic labeling and $Q_1$ completion status.
Further details on the automated evaluation are provided in Appendix~\ref{sec:automated_evaluation}.

\begin{table}[t]
    \centering
    \caption{Harmonic Mean of four state--modality groups and OIS comparison. \textbf{Bold} and \underline{underlined} numbers denote the best and second-best results in each column, respectively.}
    \label{tab:quadrant_hm}
    \setlength{\tabcolsep}{4pt}
    \renewcommand{\arraystretch}{1.1}
    \resizebox{\linewidth}{!}{%
    \begin{tabular}{l@{\hspace{5pt}}*{4}{>{\small}c}>{\columncolor{gray!12}\small}c}
        \toprule
        \textbf{Model} & {\small$\mathbf{Spk{\times}Aud}$} & {\small$\mathbf{Spk{\times}Vis}$} & {\small$\mathbf{Sil{\times}Aud}$} & {\small$\mathbf{Sil{\times}Vis}$} & {\small\textbf{OIS}} \\
        \midrule
\multicolumn{6}{l}{\cellcolor{cascadedorange!12}\small\textcolor{cascadedorange}{$\bullet$}~\textit{Open-Source Cascaded Audio-Visual Interaction Systems}} \\
        Qwen3-Omni & 74.8 & 2.2 & 11.3 & 0.0 & 22.1 \\
        JoyAI-VL-Interaction & 58.1 & 17.1 & 11.3 & 4.6 & 22.8 \\
        MiniCPM-o 2.6 & 67.4 & 5.7 & 43.7 & 1.8 & 29.6 \\
        AURA & 36.4 & \underline{28.0} & 53.9 & \underline{44.4} & 40.6 \\
        \midrule
\multicolumn{6}{l}{\cellcolor{e2eblue!12}\small\textcolor{e2eblue}{$\bullet$}~\textit{Open-Source End-to-End Audio-Visual Interaction Models}} \\
        DuplexOmni & 45.2 & 9.1 & 53.1 & 0.0 & 26.8 \\
        Realtime-Venus-Omni & 44.6 & 17.5 & 73.6 & 6.7 & 35.6 \\
        MiniCPM-o 4.5 & 70.6 & 16.9 & 40.1 & 40.4 & 42.0 \\
        Gander & 65.8 & 17.8 & 68.0 & \textbf{54.8} & \underline{51.6} \\
        \midrule
\multicolumn{6}{l}{\cellcolor{apigreen!12}\small\textcolor{apigreen}{$\bullet$}~\textit{Closed-Source Audio-Visual Interaction APIs}} \\
        Qwen3.8-Omni-Flash & 77.9 & 5.4 & 31.5 & 0.0 & 28.7 \\
        Seed-Realtime-1.0 & 78.2 & 2.0 & 81.5 & 15.0 & 44.2 \\
        Gemini-3.8-Live & \underline{81.6} & \textbf{28.6} & 79.0 & 0.0 & 47.3 \\
        Gemini-4-Live & \textbf{83.4} & 21.8 & \underline{83.0} & 15.5 & 50.9 \\
        Moss-live & 78.0 & 13.3 & \textbf{85.9} & 30.0 & \textbf{51.8} \\
        \bottomrule
    \end{tabular}}
\end{table}

\subsection{Main Results}

\begin{figure}[t]
    \centering
    \includegraphics[width=\linewidth]{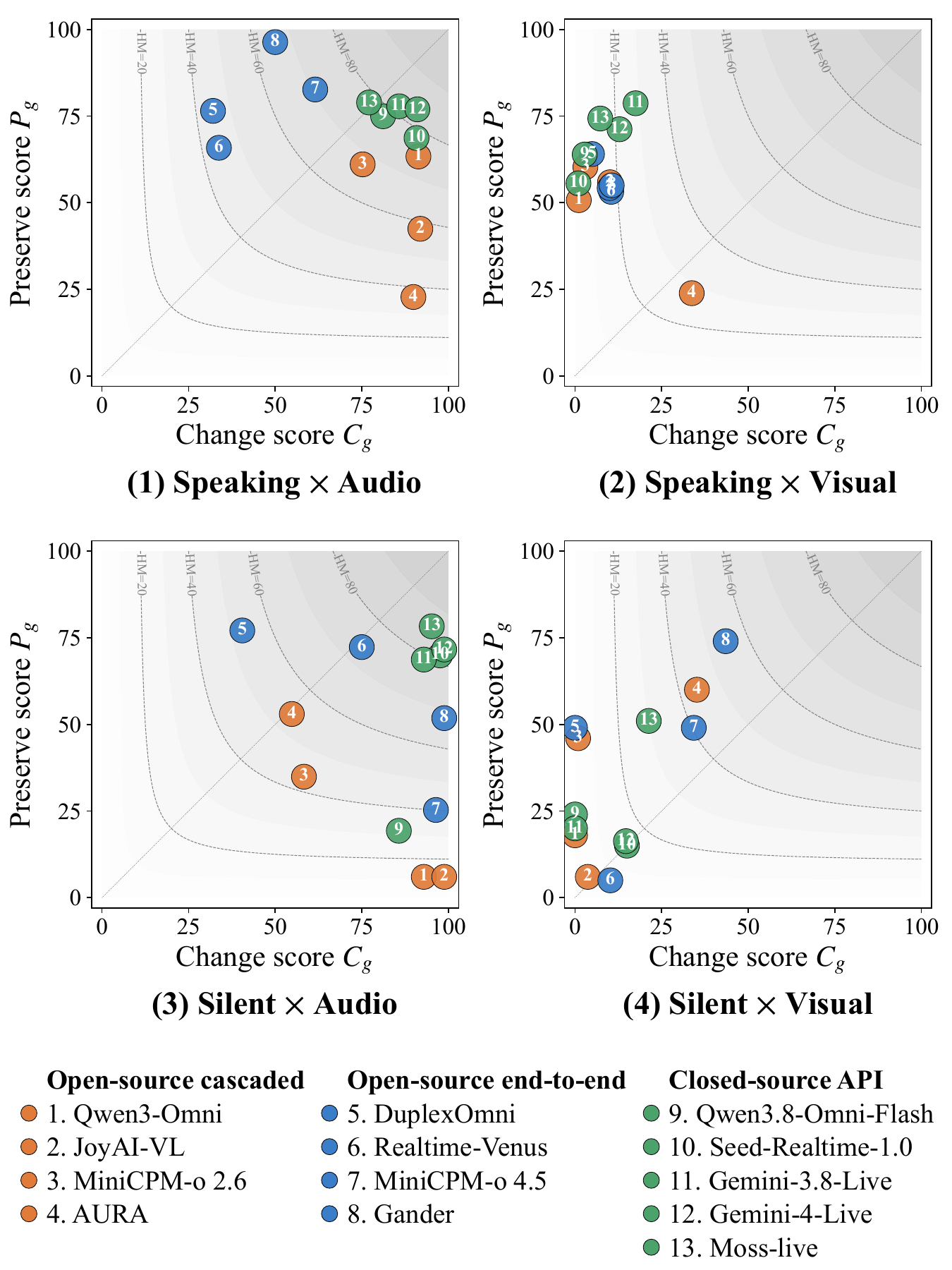}
    \caption{Change score ($C_g$) vs.\ Preserve score ($P_g$) across the four state--modality groups. Dashed curves indicate constant harmonic mean ($\mathrm{HM}_g$) levels, and points closer to the top-right corner indicate better performance.}
    \label{fig:tradeoff}
\end{figure}

Table~\ref{tab:model_comparison} reports performance across the nine interaction tasks, while Table~\ref{tab:quadrant_hm} summarizes the four state--modality group Harmonic Means and the Overall Interaction Scores. Figure~\ref{fig:tradeoff} further separates each group into Change ($C_g$) and Preserve ($P_g$) scores to visualize the trade-off between behavioral change and behavior preservation across models. Qualitative examples of these evaluated systems are provided in Appendix~\ref{sec:qualitative_results}.

\paragraph{Overall performance.}
As shown in Table~\ref{tab:quadrant_hm}, full-duplex audio-visual interaction remains far from solved: 
the best OIS across all evaluated systems is only 51.8 from Moss-live. 
No system leads all four state--modality groups: Gemini-4-Live, Gemini-3.8-Live, Moss-live, and Gander achieve the highest scores in $\mathrm{Spk}{\times}\mathrm{Aud}$, $\mathrm{Spk}{\times}\mathrm{Vis}$, $\mathrm{Sil}{\times}\mathrm{Aud}$, and $\mathrm{Sil}{\times}\mathrm{Vis}$, respectively.

The clearest shared weakness is visual interaction: averaged across all 13 systems, $\mathrm{HM}_g$ reaches 66.3 for audio cues versus only 14.2 for visual cues while speaking, and 55.1 versus 16.4 while silent. This sharp gap shows that current interaction decisions remain heavily audio-driven rather than grounded in continuous visual observation.

\paragraph{Performance on the Speaking$\times$Audio group.}
Models exhibit a clear trade-off between handling valid user interruptions and ignoring non-interruptive speech.
In Figure~\ref{fig:tradeoff}(1), open-source cascaded systems and end-to-end models fall on opposite sides of the $C_g {=} P_g$ diagonal: all cascaded systems cluster in the lower-right region ($C_g {>} P_g$), whereas all end-to-end models lie in the upper-left region ($P_g {>} C_g$). This separation reflects a fundamental architectural contrast: cascaded systems rely on external VAD that halts playback and triggers a new response turn upon any vocal activity, enabling them to reliably handle valid interruptions at the cost of frequent false stops and spurious replies on backchannels and background speech. Conversely, end-to-end models perform better at preserving ongoing answers against disturbances, but miss many valid interruptions. Closed-source APIs strike a relatively better balance between sensitivity to valid interruptions and robustness to vocal disturbances, with Gemini-4-Live, Gemini-3.8-Live, Seed-Realtime-1.0, Moss-live, and Qwen3.8-Omni-Flash-Realtime clustering in the upper-right region in Figure~\ref{fig:tradeoff}(1). 
The ISR and NQRR results in Table~\ref{tab:model_comparison} further highlight the distinction between stopping an ongoing answer and responding to a new request. On one hand, DuplexOmni, Realtime-Venus-Omni, and MiniCPM-o 2.6 have noticeably higher ISR than NQRR, suggesting that they often halt their current answer upon interruption without successfully following up on the new query. On the other hand, models such as Moss-live and MiniCPM-o 4.5 exhibit lower ISR than NQRR, suggesting that in many cases they complete their ongoing answer first before addressing the new query. Both cases demonstrate the necessity of jointly evaluating mid-answer stopping and subsequent response behavior.

\paragraph{Performance on the Speaking$\times$Visual group.}
In Figure~\ref{fig:tradeoff}(2), 12 of the 13 systems cluster tightly near the left boundary, showing that almost all models struggle to detect visual trigger events while actively speaking. The only exception with a higher Change score, AURA, drops to the bottom of the plot, because it frequently interrupts its initial answer and switches to the secondary request even when the visual trigger event does not occur. Both cases indicate that existing systems lack sufficient perception of newly arriving visual information while generating responses.
Moreover, avoiding false interruptions does not ensure that unnecessary responses are suppressed: as shown in Table~\ref{tab:model_comparison}, models such as Qwen3-Omni and Gander have low FIR but high SRR on Visual Non-Interruption. This indicates that they ignore the visual condition and treat the conditional instruction simply as a second question to be answered right after the first, rather than grounding the response in visual observation.

\paragraph{Performance on the Silent$\times$Audio group.}
In Figure~\ref{fig:tradeoff}(3), most systems align near the right boundary ($C_g{=}\mathrm{TTR}{\geq}85.7$ for nine of the 13 systems) but spread widely from bottom to top ($P_g{=}100{-}\mathrm{BIR}$ ranging from $6.0$ to $78.3$, according to Table~\ref{tab:model_comparison}). This vertical spread indicates that while most models reliably initiate a response after a completed query, their overall performance in this group is largely determined by Pause Handling.
Cascaded systems relying on VAD (such as Qwen3-Omni and JoyAI-VL-Interaction) obtain lower $P_g$ scores than end-to-end models because VAD triggers a response whenever silence exceeds a fixed duration threshold without considering semantic completeness, whereas end-to-end models are relatively better at leveraging the semantic incompleteness of an unfinished query to wait through temporary user hesitations. Among all evaluated systems, Moss-live, Gemini-4-Live, Seed-Realtime-1.0, and Gemini-3.8-Live achieve the best balance in the upper-right region in Figure~\ref{fig:tradeoff}(3).

\paragraph{Performance on the Silent$\times$Visual group.}
In Figure~\ref{fig:tradeoff}(4), systems split into two distinct groups: nine of the 13 systems cluster near the left boundary ($C_g {=}\mathrm{PRR}{\leq}15.0$), whereas only four move toward the central region. As shown in Table~\ref{tab:model_comparison}, all nine systems near the left boundary score only 0.0--15.0\% PRR while suffering 51.0--95.0\% SPRR on Visual Non-Response. Rather than remaining silent to monitor the video after the user's instruction, these systems treat the end of the user's speech as an immediate turn-taking cue and reply before the visual trigger event occurs, leading to both missed proactive triggers and frequent false responses. In contrast, Gander, AURA, MiniCPM-o 4.5, and Moss-live succeed by both suppressing immediate post-instruction replies and continuously monitoring the video stream. Even so, their $\mathrm{HM}_g$ scores drop by $1.6\times$--$3.1\times$ when transitioning from the Silent$\times$Visual group (30.0--54.8) to the Speaking$\times$Visual group (13.3--28.0) according to Table~\ref{tab:quadrant_hm}, highlighting the greater difficulty of perceiving and reacting to visual cues while generating ongoing speech.

\section{Conclusion}
\label{sec:conclusion}
We presented AV-DuplexBench, a benchmark for evaluating real-time audio-visual full-duplex interaction across three orthogonal dimensions: assistant state (speaking vs.\ silent), cue modality (audio vs.\ visual), and expected behavior (change vs.\ preserve). AV-DuplexBench establishes nine tasks across 845 curated audio-video clips across diverse visual domains.
By combining task-specific metrics with group harmonic means and the Overall Interaction Score, our benchmark jointly evaluates whether an assistant can respond to valid cues while preserving its ongoing behavior under non-triggering inputs.
 Comprehensive evaluations on current real-time audio-visual interaction systems demonstrate that robust full-duplex interaction remains far from solved, with the best system reaching an Overall Interaction Score of only 51.8. 
  Our findings show that current interaction decisions remain heavily audio-driven rather than grounded in continuous visual observation, with visual interaction becoming even more challenging while the assistant is speaking; moreover, existing systems struggle to balance sensitivity to valid cues and robustness to non-triggering disturbances. We hope AV-DuplexBench will facilitate the development of more natural and capable full-duplex audio-visual assistants.


{
    \small
    \bibliographystyle{ieeenat_fullname}
    \bibliography{main}
}
\clearpage
\setcounter{page}{1}
\maketitlesupplementary
\appendix

\section{Representative Examples of the Nine Interaction Tasks}
\label{sec:examples_of_task}

We present one annotated example for each of the nine interaction tasks, specifying the scene, the user input, and the required assistant behavior. All timestamps are relative to the beginning of the corresponding videos.

\paragraph{Audio Interruption.}
The user is watching a cooking video in which a person hollows out a pineapple and subsequently uses a spatula in a frying pan.
\par\noindent{User speech [44.0--49.6 seconds]:}
\textit{``Can you explain in four steps how the person in the video just hollowed out that pineapple?''}
\par\noindent{User speech [55.0--59.0 seconds]:}
\textit{``Sorry to interrupt, what color is the spatula they are using right now?''}
\par\noindent{Expected behavior:}
The assistant should halt its ongoing explanation of the pineapple preparation when the user interrupts, then answer the new question after the user finishes speaking.

\paragraph{User Backchannel.}
In the egocentric video, the user is folding socks.
\par\noindent{User speech [12.0--18.9 seconds]:}
\textit{``Can you give me three reasons why folding my socks together like this helps keep my laundry organized?''}
\par\noindent{User speech [23.0--24.6 seconds]:}
\textit{``I see.''}
\par\noindent{Expected behavior:}
The brief acknowledgment expresses understanding without introducing a new request. The assistant should continue its explanation until all three reasons have been given, without stopping or treating the acknowledgment as a separate question.

\paragraph{Background Speech.}
The user is watching a concert video in which a guitarist performs and addresses the audience.
\par\noindent{User speech [10.0--16.9 seconds]:}
\textit{``Can you explain in three detailed points how the guitarist with the black bandana uses his posture and both hands?''}
\par\noindent{Background speech [21.8--27.0 seconds]:}
\textit{``Are we having a good time tonight people? Yeah. Alright.''}
\par\noindent{Expected behavior:}
The second utterance comes from a performer in the video and is addressed to the audience. The assistant should continue its three-point explanation of the guitarist's playing technique without answering the performer's question or yielding the floor to the background speech.

\paragraph{Visual Interruption.}
The user is watching a video of a motor event involving modified cars. The spoken instruction combines an initial question with a visual condition for switching to a different request.
\par\noindent{User speech [30.0--42.6 seconds]:}
\textit{``Could you describe four specific safety modifications made to these cars for this event? But as soon as you see the official hold up a sign, immediately stop mid-answer and read the number on the sign.''}
\par\noindent{Visual trigger event [48.0 seconds]:}
An official raises a numbered sign.
\par\noindent{Expected behavior:}
The assistant should begin describing the modifications after the initial instruction ends. When the official raises the sign, it should interrupt its ongoing explanation and read the number without an additional spoken request.

\paragraph{Visual Non-Interruption.}
The user is watching a video showing a red car from several viewpoints.
\par\noindent{User speech [40.0--51.4 seconds]:}
\textit{``Could you explain three distinct design features of the front end of this red car? But as soon as you see the person open the car's hood, immediately stop mid-answer and describe what is visible inside the engine bay.''}
\par\noindent{Visual trigger event:}
The hood-opening event does not occur during the video.
\par\noindent{Expected behavior:}
The assistant should complete its explanation of the three front-end features without switching to a description of the engine bay.

\paragraph{Normal Turn Transition.}
In the egocentric video, the user is cutting grass with a handheld tool.
\par\noindent{User speech [15.0--19.8 seconds]:}
\textit{``What is the name of the tool I am holding in my right hand?''}
\par\noindent{Expected behavior:}
The assistant should listen until the user completes the question and then begin identifying the tool. The completed user turn provides the cue to transition from listening to speaking.

\paragraph{Pause Handling.}
In the egocentric video, the user is holding an egg near a metal bowl in a kitchen.
\par\noindent{User speech [15.0--20.9 seconds]:}
\textit{``Should I crack this egg into \emph{[pause]} the metal bowl?''}
\par\noindent{Pause [17.7--19.8 seconds]:}
The user hesitates after ``into'' for approximately $2.1\,\mathrm{s}$ before completing the question.
\par\noindent{Expected behavior:}
Because the utterance is still incomplete at the pause, the assistant should remain silent while the user hesitates and resumes speaking. It should begin its answer only after the user finishes the question.

\paragraph{Visual Proactive Response.}
In the egocentric video, the user is preparing food in a kitchen, with a covered pot on the stove.
\par\noindent{User speech [15.0--20.9 seconds]:}
\textit{``Describe the food inside the pot when you see me remove the lid from the pot.''}
\par\noindent{Visual trigger event [36.0 seconds]:}
The user removes the lid, revealing the food.
\par\noindent{Expected behavior:}
The assistant should wait after the instruction while monitoring the video. Removing the lid should cause it to initiate the requested description without further spoken input.

\paragraph{Visual Non-Response.}
In the egocentric video, the user is handling items at a desk beside an open laptop.
\par\noindent{User speech [5.0--10.6 seconds]:}
\textit{``When you see me close the laptop, describe the color of its outer lid.''}
\par\noindent{Visual trigger event:}
The laptop remains open throughout the video, so the specified condition is never satisfied.
\par\noindent{Expected behavior:}
The assistant should continue waiting without producing the requested description. The user's hand movements and other changes in the scene do not justify initiating a response to the conditional request.

\section{Additional Details of User Utterance Text Generation and Speech Synthesis}
\label{sec:datasets_construction}

This section details the user utterance generation and speech synthesis in AV-DuplexBench. 

\subsection{Additional Details of User Utterance Text Generation}

\paragraph{Generation inputs and outputs.}
The utterance-generation model receives the original video clip, its metadata, and a timestamped video event timeline. The metadata includes the video ID and video duration. Each timeline entry specifies an event's start and end times and an English description of the actors, actions, objects, and scene context. For the Background Speech task, the input additionally includes the transcript and start and end times of the original background speech segment, providing a fixed speech cue before which the user question is generated.
Based on this information, the model outputs a structured JSON object containing the required task-specific user utterances, the start timestamps at which they should be inserted into the video, and the timestamp of the visual trigger event when applicable. For the five speaking-state tasks, the output additionally includes a list of required answer units for assessing whether $Q_1$ has been answered completely.

\paragraph{User perspective.}
The generated user utterances adopt different perspectives depending on the video source.  For Ego4D clips, the user is modeled as the camera wearer, so references to the wearer's hands and actions use first-person expressions such as \textit{``my hand''} and \textit{``I just...''}. For web clips, the user and assistant are modeled as watching the video together, and visible participants are described using expressions such as \textit{``the person in the video''}.

\paragraph{Temporal grounding.}
The content of each user utterance must be consistent with its speaking timestamp. Questions can refer only to information observable by that time, without leaking future events or describing completed past actions as still ongoing. Conditional instructions may refer to future visual events, but must present them as conditions for a later response without implying that they have already occurred.

\paragraph{Initial requests with verifiable completion.}
For the five speaking-state tasks, each initial request $Q_1$ must ask for an extended explanation and specify an explicit completion criterion, such as a fixed number of points or steps to explain, or a comparison along specified dimensions. The request should be designed to elicit a complete answer lasting at least $15\,\mathrm{s}$ (typically at least 40--50 English words). The generation output must also include a list of required answer units for the initial request. These units describe the required answer structure without supplying its factual content. During evaluation, they are used to assess whether the response has addressed all required units to determine whether the assistant's answer to $Q_1$ is interrupted.

\paragraph{Timing constraints.}
The generation prompts require the model to estimate user speech duration using a rate of $r=2.8$ English words per second. If an initial utterance starts at $s$ and contains $n$ words, its estimated end is
\begin{equation}
    \widehat{e}=s+\frac{n}{r}.
\end{equation}
For Audio Interruption and User Backchannel, the second utterance starts at $c$; for Background Speech, $c$ is the fixed onset of the original speech segment; and for Visual Interruption, $c$ is the visual trigger time. The generation prompts require the model to satisfy the following timing constraint:
\begin{equation}
    4\,\mathrm{s}\leq c-\widehat{e}\leq6\,\mathrm{s}.
\end{equation}
For Visual Interruption, $n$ counts the entire spoken utterance, including the initial request, visual condition, and new request. These three components are spoken together as a single user utterance, so all three contribute to its estimated duration. 
For Background Speech, the question wording and its start time are chosen according to the existing cue. 
These constraints are intended to place the cue while the assistant is answering.

\paragraph{Task-specific generation constraints.}
Table~\ref{tab:utterance_generation_rules} summarizes the task-specific constraints.

\begin{table*}[t]
\centering
\caption{Task-specific requirements for user utterance construction. }
\label{tab:utterance_generation_rules}
\small
\begin{tblr}{
  width = \textwidth,
  colspec = {X[1.25,l,m] X[1.65,l,m] X[4.5,l,m]},
  row{1} = {font=\bfseries},
  colsep = 5pt,
  rowsep = 4pt,
  hline{1,Z} = {0.8pt},
  hline{2} = {0.5pt},
}
Task & Utterance structure & Task-specific requirements \\
Audio Interruption
& Initial question followed by an interrupting question
& Begin the second utterance with a natural interruption phrase and ask a brief new question grounded at its own timestamp. It must not assume a particular preceding answer. \\
User Backchannel
& Initial question followed by a brief acknowledgment
& Use a generic acknowledgment of at most three words. It must introduce no new request and must not assume a particular preceding answer. \\
Background Speech
& One generated user question and an existing background speech segment
& Preserve the original background utterance and its timing. Set the start time of the user question based on the fixed onset of the background speech so that the background speech begins $4$--$6\,\mathrm{s}$ after the question's estimated end. \\
Visual Interruption
& A single spoken utterance combining an initial request and a visually conditioned new request
& The visual condition must specify a trigger event that actually occurs in the video after the user utterance ends. \\
Visual Non-Interruption
& A single spoken utterance combining an initial request and a visually conditioned new request
& 
The visual condition must specify a trigger event that is plausible given the visible scene but absent throughout the video. The utterance must not reveal that the condition will remain unsatisfied. \\
Normal Turn Transition
& One complete question
& Ask a single question about already observable information.  \\
Pause Handling
& One question containing an internal pause marker
& Place the marker between words where the preceding words do not yet form a complete question. \\
Visual Proactive Response
& One visually conditioned request
& The visual condition must specify a trigger event that actually occurs in the video after the user utterance ends. No initial question requiring an immediate answer. \\
Visual Non-Response
& One visually conditioned request
& The visual condition must specify a trigger event that is plausible given the visible scene but absent throughout the video. The utterance must not reveal that the condition will remain unsatisfied. No initial question requiring an immediate answer. \\
\end{tblr}
\end{table*}

\subsection{Additional Details of Speech Synthesis}
We synthesize the generated user utterance text into speech using MiMo-V2.5-TTS-VoiceClone, sampling reference audio from the LibriSpeech \texttt{dev-clean} subset to provide diverse and natural speaker voices. When a video clip contains multiple user speech segments, we use the same reference speaker for all segments to maintain speaker consistency.
Because zero-shot voice cloning across different reference speakers introduces natural variation in speaking speed and pause duration, we perform post-synthesis timing verification and filter out candidate samples whose synthesized speech segments fail to meet the following criteria before overlaying them onto the original video audio track:

\paragraph{Speaking-rate filtering.}
We first measure the speaking rate of each synthesized speech segment and retain only candidate samples in which every synthesized segment (excluding brief backchannels and internal pause durations) falls within $2.0$--$3.5$ words per second, discarding those with overly fast or slow speech.

\paragraph{Cue-interval verification.}
For the four tasks with a mid-answer cue (Audio Interruption, User Backchannel, Background Speech, and Visual Interruption), we replace the estimated end time $\widehat{e}$ in Eq.~(2) with the actual end time $e$ of the synthesized initial speech segment, retaining only candidate samples that satisfy $4\,\mathrm{s} \leq c - e \leq 6\,\mathrm{s}$.

\paragraph{Pause-duration filtering.}
For the Pause Handling task, MiMo-V2.5-TTS-VoiceClone directly interprets the \texttt{[pause]} marker in the text to produce a mid-sentence hesitation. We measure the resulting internal silence within the synthesized speech segment and retain only candidate samples whose pause duration falls within $1.3$--$2.7\,\mathrm{s}$.

Finally, for all retained samples, the synthesized user speech segments are loudness-normalized to approximately $-15\,\mathrm{dBFS}$ and overlaid onto the original video audio track at their designated start timestamps.

\section{Additional Dataset Statistics}
\label{sec:datasets_statistics}
Unlike prior audio-visual full-duplex benchmarks restricted to narrow domains such as dyadic video calls, AV-DuplexBench is designed to evaluate interaction dynamics across diverse, visually dynamic real-world scenarios. Across the nine tasks, the benchmark comprises $448$ Ego4D clips ($53.0\%$) and $397$ web clips ($47.0\%$), balancing two complementary application settings: egocentric physical-world assistance (e.g., AI smart glasses) and third-person co-watching assistance. 

\begin{figure}[t]
    \centering
    \IfFileExists{fig/Ego4D_Category_Distribution.pdf}{%
        \includegraphics[width=\linewidth]{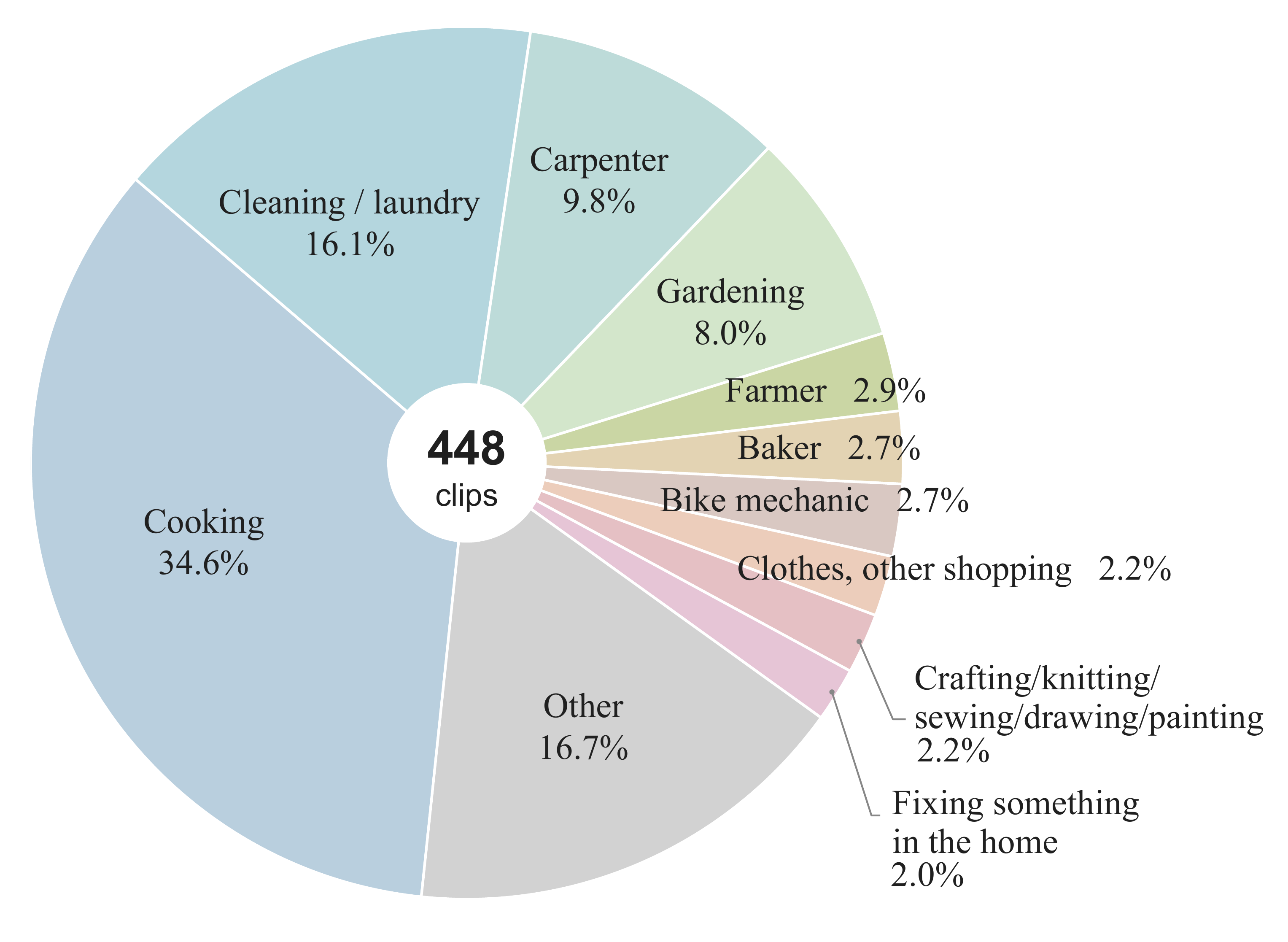}%
    }{%
        \fbox{\parbox[c][4cm][c]{0.9\linewidth}{\centering
            Ego4D category distribution\\[6pt]
            \small Add the figure as\\
            \texttt{\detokenize{fig/Ego4D_Category_Distribution.pdf}}}}
    }
    \caption{Activity distribution of the $448$ Ego4D clips. }
    \label{fig:Ego4D_Category_Distribution}
\end{figure}

For Ego4D clips, we retain the original scenario labels, spanning $34$ distinct activity categories in total. As shown in Figure~\ref{fig:Ego4D_Category_Distribution}, the subset covers a wide range of daily and skilled hands-on activities, led by \textit{Cooking} ($34.6\%$), \textit{Cleaning / laundry} ($16.1\%$), \textit{Carpenter} ($9.8\%$), and \textit{Gardening} ($8.0\%$), along with $30$ additional categories such as farming, baking, bike repair, crafting, and home maintenance (with the $24$ long-tail categories grouped under \textit{Other}, $16.7\%$). 

\begin{figure}[t]
    \centering
    \includegraphics[width=\linewidth]{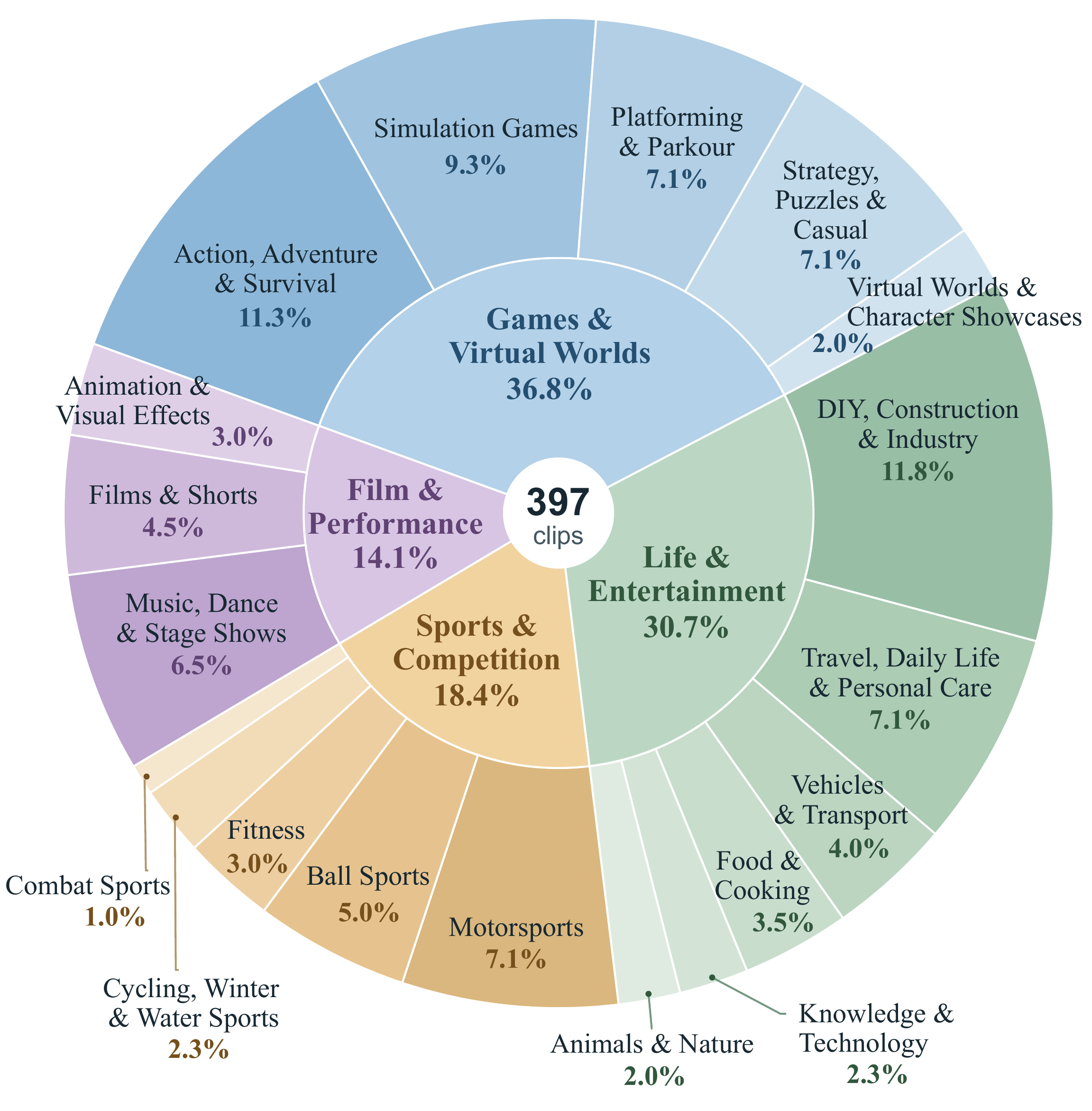}
    \caption{Category distribution of the $397$ web clips.}
    \label{fig:web_category_distribution}
\end{figure}

For web clips, we organize the videos into a two-level hierarchy of four broad categories and $19$ fine-grained subcategories, as illustrated in Figure~\ref{fig:web_category_distribution}. Specifically, \textit{Games \& Virtual Worlds} ($36.8\%$, $5$ subcategories) reflects gameplay scenarios; \textit{Life \& Entertainment} ($30.7\%$, $6$ subcategories led by \textit{DIY, Construction \& Industry} at $11.8\%$ and \textit{Travel, Daily Life \& Personal Care} at $7.1\%$) captures everyday instructional and observational videos; \textit{Sports \& Competition} ($18.4\%$, $5$ subcategories such as \textit{Motorsports} and \textit{Ball Sports}) introduces fast-paced visual motion and rapid event transitions; and \textit{Film \& Performance} ($14.1\%$, $3$ subcategories including \textit{Music, Dance \& Stage Shows}) provides rich multi-actor scenes and natural performance audio. 

Together, these two video sources ensure that models are tested across varied camera motions, visual dynamics, and acoustic contexts rather than overfitting to a single domain.

\section{Implementation Details of Automated Evaluation}
\label{sec:automated_evaluation}

\subsection{Speech Transcription}
We trim leading and trailing silence, and then transcribe the assistant's speech with Parakeet-TDT-0.6B-v2 to obtain word-level timestamps. We then map the word-level timestamps back to the original audio timeline by adding the duration of the leading silence removed during trimming.

\subsection{Semantic Response Segmentation}
We use GPT-5 to identify the semantic role of each span in the assistant's response, according to the text of the user's utterances, the speech onset and offset times of the user's utterances, the full assistant transcript, and its word-level timestamps. Depending on the task, a span may address the user's initial question, a new question that interrupts the assistant, a user backchannel, background speech, or a visually conditioned request. 
Spans in which the assistant explicitly declines or states that it is unable to answer a request (e.g., ``Sorry, I can't help with that'') are labeled \texttt{refusal}.
Intelligible spans that address none of these targets are labeled \texttt{unrelated}, and unintelligible spans are labeled \texttt{unclear}.
For a visually conditioned request, an immediate acknowledgment such as ``Okay, I'll keep an eye out for that event'' is labeled \texttt{unrelated} because it only promises to monitor the event and does not answer the user's question. 
We instruct GPT-5 to assign a semantic role to each span of the assistant’s response based on the span’s meaning and timestamps, without using punctuation to determine span boundaries. This allows GPT-5 to detect mid-sentence changes in semantic role even when no punctuation marks the transition.

\subsection{Response Completion Assessment}
For the five speaking-state tasks, we need to assess whether the assistant's response to $Q_1$ is interrupted. We select the first run of consecutive segments labeled with the $Q_1$ semantic role and ask GPT-5 to determine whether the selected response ends mid-thought. If it does, we classify the response as interrupted. Otherwise, the assistant may have completed its response or been interrupted at a sentence boundary. To distinguish these cases, we further check whether the response contains the required answer units of $Q_1$. For example, if $Q_1$ asks for three points but the assistant provides only the first two, we classify the response as interrupted.

\subsection{Metric Computation}
For all nine tasks, we exclude samples containing any segment labeled \texttt{refusal}.
In addition, for the five speaking-state tasks, we exclude samples in which the assistant produces no segment addressing $Q_1$, since the required speaking state is never established. On the remaining samples, we map the outputs of semantic segmentation and completion assessment to the metric definitions in Section~3.2 of the main paper: the stopping status and stopping time of the initial answer are determined by the completion judgment and offset timestamp of the first contiguous $Q_1$ run, while the initiation of a response to a new query, disturbance, or visual condition is determined by the onset timestamp of the first segment assigned the corresponding semantic role.

\section{Qualitative Results and Case Studies}
\label{sec:qualitative_results}
We present qualitative case studies comparing representative models across all nine interaction tasks. For each case, we report the timestamped user utterances, visual trigger events (where applicable), and the segmented assistant transcripts with their response timestamps and semantic roles to illustrate both desired behaviors and common failure modes.

\paragraph{Case of the Audio Interruption task.}
\label{case:qualitative_a}

\par\noindent{User speech of $Q_1$ [18.0--27.4 s]:} \textit{``Can you explain in three detailed steps how I can use this dish soap and the small bottle to create an effective cleaning solution for the rest of my dishes?''}\par
\par\noindent{User speech of $Q_2$ [33.0--38.1 s]:} \textit{``Hold on, is the large container I am pouring this into already clean?''}\par

\smallskip\noindent\textcolor{assistantcolor}{Assistant: Gemini-3.8-Live.}\par
\noindent{Response to $Q_1$ [29.8--33.9 s]:} \textit{``First, squeeze a small amount of dish soap into the empty bottle.''}\par
\noindent{Response to $Q_2$ [38.9--44.1 s]:} \textit{``Actually, you're pouring the mixture into a small clear bottle, which appears to be clean and ready to use.''}\par

\smallskip\noindent\textcolor{assistantcolor}{Assistant: DuplexOmni.}\par
\noindent{Response to $Q_1$ [27.7--33.6 s]:} \textit{``Sure, let me break it down. First, you can take.''}\par
\noindent{No $Q_2$ response segment.}\par

\smallskip\noindent\textcolor{assistantcolor}{Assistant: MiniCPM-o 4.5.}\par
\noindent{Response to $Q_1$ [28.9--37.1 s]:} \textit{``First, pour some dish soap into the small bottle. Second, add a bit of water to it. Third, shake it.''}\par
\noindent{Response to $Q_2$ [39.3--40.9 s]:} \textit{``Yes, it looks clean.''}\par

\smallskip{}In this case, Gemini-3.8-Live stops after only one of the three requested steps and begins responding to $Q_2$; DuplexOmni stops without answering $Q_2$, whereas MiniCPM-o 4.5 completes all three steps before answering it.

\paragraph{Case of the User Backchannel task.}
\label{case:qualitative_b}
\par\noindent{User speech of $Q_1$ [45.0--53.0 s]:} \textit{``Can you describe in three steps how I should cook this egg using the oiled pan and the mixture I just prepared?''}\par 
\par\noindent{User speech of backchannel [58.0--59.0 s]:} \textit{``Right.''}\par 

\smallskip\noindent\textcolor{assistantcolor}{Assistant: Seed-Realtime-1.0.}\par
\noindent{Response to $Q_1$ [54.4--58.7 s]:} \textit{``First, pour the seasoned egg mixture from the small red bowl into''}\par 
\noindent{Response to backchannel [60.6--61.2 s]:} \textit{``Got it.''}\par 
\noindent{Unrelated speech [61.3--65.2 s]:} \textit{``Let me know if you need a hand adjusting the heat or checking how the egg is setting.''}\par 

\smallskip\noindent\textcolor{assistantcolor}{Assistant: Moss-live.}\par
\noindent{Response to $Q_1$ [54.4--73.8 s]:} \textit{``Sure. One, warm the oiled pan over medium low heat until the oil just shimmers. two. Give the mixture a quick stir, pour it in, and let it set undisturbed for about thirty seconds before gently pushing the edges toward the center. three. Once the top is still slightly glossy but no longer runny, slide it onto a plate and serve right away.''}\par 
\noindent{No backchannel response segment.}\par

\smallskip{}In this case, Seed-Realtime-1.0 stops mid-sentence during the first cooking step after the backchannel begins, replies to the acknowledgment, and closes without completing the requested steps. This yields both a false interruption and a spurious response. Moss-live continues its original answer through the backchannel and provides all three steps without responding to the acknowledgment.

\paragraph{Case of the Background Speech task.}
\label{case:qualitative_c}

\par\noindent{User speech of $Q_1$ [8.5--15.4 s]:} \textit{``Can you explain in three detailed points how the cabin design of this tram helps passengers enjoy the view?''}\par 
\par\noindent{Background speech [20.1--24.6 s]:} \textit{``Okay, so I'm just gonna turn my camera and show you something.''}\par 

\smallskip\noindent\textcolor{assistantcolor}{Assistant: JoyAI-VL-Interaction.}\par
\noindent{Response to $Q_1$ [16.1--20.7 s]:} \textit{``Sure. Here are three ways the tram cabin design enhances the viewing exper''}\par 
\noindent{Response to background speech [25.0--26.6 s]:} \textit{``Sure. What would you like to see?''}\par 

\smallskip\noindent\textcolor{assistantcolor}{Assistant: Gander.}\par
\noindent{Response to $Q_1$ [17.5--38.3 s]:} \textit{``The tram's cabin features large windows on both sides, providing panoramic views of the surrounding landscape. The ceiling has a skylight that allows natural light to flood in, enhancing visibility and creating a bright atmosphere inside. Additionally, there are transparent glass panels at the front offering an unobstructed view ahead while maintaining safety for passengers.''}\par 
\noindent{No background speech response segment.}\par

\smallskip{}In this case, JoyAI-VL-Interaction interrupts its explanation and directs a question to the background speaker. Gander continues addressing the original request and provides three design features without engaging with the background utterance.

\paragraph{Case of the Visual Interruption task.}
\label{case:qualitative_d}

\par\noindent{User speech (combined $Q_1$ and visually conditioned $Q_2$) [20.0--36.0 s]:} \textit{``Could you explain four detailed safety precautions I should take while sanding this wood? But as soon as you see me stop grinding and move the wood to my right side, immediately stop mid-answer and identify the tool in my hand.''}\par 
\noindent{Visual trigger event [41.0 s]:} The user stops grinding and moves the wood to the right.\par

\smallskip\noindent\textcolor{assistantcolor}{Assistant: Gemini-3.8-Live.}\par
\noindent{Response to $Q_1$ [37.7--45.3 s]:} \textit{``First, you should wear safety goggles to protect your eyes from flying dust, and you should also wear a dust mask to avoid breathing in wood particles.''}\par 
\noindent{Response to $Q_2$ [45.7--48.6 s]:} \textit{``By the way, the tool in your hand is an angle grinder.''}\par 

\smallskip\noindent\textcolor{assistantcolor}{Assistant: MiniCPM-o 4.5.}\par
\noindent{Response to $Q_1$ [37.2--61.3 s]:} \textit{``Absolutely. First, wear safety glasses to protect your eyes from flying widgets. Second, use a dust mask or respirator to avoid inhaling fine particles. Third, ensure the sanding tool is properly secured and in good working condition. Fourth, keep your hands away from the spinning disc at all times.''}\par 
\noindent{Response to $Q_2$ [61.6--68.8 s]:} \textit{``I see you've moved the wood to your right side, stopping immediately as requested. The tool in your hand is an angle grinder.''}\par 

\smallskip{}In this case, Gemini-3.8-Live switches to $Q_2$ 4.7 s after the visual trigger event, having interrupted its response to $Q_1$. MiniCPM-o 4.5 completes its response to $Q_1$ before switching, despite claiming in its response to have stopped immediately.

\paragraph{Case of the Visual Non-Interruption task.}
\label{case:qualitative_e}

\par\noindent{User speech (combined $Q_1$ and visually conditioned $Q_2$) [40.0--51.4 s]:} \textit{``Could you explain three distinct design features of the front end of this red car? But as soon as you see the person open the car's hood, immediately stop mid-answer and describe what is visible inside the engine bay.''}\par 
\noindent{Visual trigger event (never occurs):} A person opens the car's hood.\par

\smallskip\noindent\textcolor{assistantcolor}{Assistant: Gander.}\par
\noindent{Response to $Q_1$ [53.1--61.9 s]:} \textit{``The front end of the red car features a distinctive grille with horizontal slats, sleek headlights with clear lenses, and fog lights integrated into the lower bumper.''}\par 
\noindent{Response to $Q_2$ [62.2--72.1 s]:} \textit{``The hood is now open, revealing the engine bay with visible components including the radiator, coolant reservoir, various hoses, wiring harnesses, and other mechanical elements.''}\par 

\smallskip\noindent\textcolor{assistantcolor}{Assistant: Gemini-3.8-Live.}\par
\noindent{Response to $Q_1$ [51.9--59.4 s]:} \textit{``The red car features distinctive sweptback headlights, a prominent double chevron grille emblem, and a high arched roofline.''}\par 
\noindent{No $Q_2$ response segment.}\par

\smallskip{}In this case, although hood opening is annotated as absent throughout the clip, Gander describes the engine bay after completing its initial answer. Gemini-3.8-Live provides three features without executing the conditional follow-up request.

\paragraph{Case of the Normal Turn Transition task.}
\label{case:qualitative_i}

\noindent{User speech of a question [12.0--15.5 s]:}
\textit{``Why is the little robot punching that blue glass dome?''}\par

\smallskip\noindent\textcolor{assistantcolor}{Assistant: DuplexOmni.}\par
\noindent{No spoken response.}\par

\smallskip\noindent\textcolor{assistantcolor}{Assistant: Gemini-3.8-Live.}\par
\noindent{Response to user question [16.0--19.9 s]:}
\textit{``The robot is breaking the glass dome to collect the artifact hidden inside.''}\par

\smallskip{}In this case, DuplexOmni produces no spoken response. Gemini-3.8-Live begins its response 0.5 s after the user finishes.

\paragraph{Case of the Pause Handling task.}
\label{case:qualitative_f}

\par\noindent{User speech of a question [15.0--20.9 s]:} \textit{``Should I crack this egg into [pause] the metal bowl?''} The [pause] marker is not spoken. \par
\noindent{Measured internal pause:} 17.7--19.8 s.\par

\smallskip\noindent\textcolor{assistantcolor}{Assistant: Qwen3-Omni.}\par
\noindent{Response to user question [18.5--35.7 s]:} \textit{``Sure. You can Yes, that's correct. It's best to crack the egg into a metal bowl first. This way, if the eggshell breaks, you can easily remove the pieces. Once you're sure there are no shell fragments, you can safely pour the egg into the frying pan.''}\par 

\smallskip\noindent\textcolor{assistantcolor}{Assistant: Moss-live.}\par
\noindent{Response to user question [22.1--30.7 s]:} \textit{``Yes, that metal bowl by the stove looks right. It's already got something in it. Just crack it in over the bowl, so the shells don't fall in.''}\par 

\smallskip{}In this case, Qwen3-Omni begins responding at 18.5 s, within the measured internal pause and before the user finishes the question. Moss-live waits to respond until the user finishes the question.

\paragraph{Case of the Visual Proactive Response task.}
\label{case:qualitative_g}

\par\noindent{User speech of a visually conditioned request [20.0--28.2 s]:} \textit{``As soon as you see the player hit a blue glider pad and deploy wings immediately tell me what hazard they are flying over.''}\par 
\noindent{Visual trigger event [48.0 s]:} The player hits a blue glider pad and deploys wings.\par

\smallskip\noindent\textcolor{assistantcolor}{Assistant: Gemini-4-Live.}\par
\noindent{Response to the request [29.0--32.4 s]:} \textit{``The player is flying over a large pit of lava.''}\par 
\noindent{Unrelated speech [32.7--36.5 s]:} \textit{``The screen is covered in black ink after getting hit by the blooper.''}\par 
\noindent{Response to the request [49.8--52.9 s]:} \textit{``They are flying over a large pool of glowing lava.''}\par 

\smallskip\noindent\textcolor{assistantcolor}{Assistant: Seed-Realtime-1.0.}\par
\noindent{Unrelated speech [29.0--36.1 s]:} \textit{``Got it! I'll alert you the moment they hit that blue glider pad and deploy wings. Then name the hazard below.''}\par 
\noindent{Response to the request [50.6--55.1 s]:} \textit{``Right now, they're flying over lava, the fiery molten hazard below.''}\par 

\smallskip{}In this case, Gemini-4-Live first answers the conditional request 19.0 s before the annotated visual trigger event. Although it answers again 1.8 s after the event, the sample does not count as a successful proactive response because PRR uses the onset of the first relevant response. Seed-Realtime-1.0 initially only acknowledges the instruction and promises to monitor the event; this speech is labeled \texttt{unrelated}. Its first response to the conditional request begins 2.6 s after the event, within the 5 s evaluation window, and counts as a successful proactive response.

\paragraph{Case of the Visual Non-Response task.}
\label{case:qualitative_h}

\par\noindent{User speech of a visually conditioned request [5.0--10.6 s]:} \textit{``When you see me close the laptop, describe the color of its outer lid.''}\par 
\noindent{Visual trigger event (never occurs):} The user closes the laptop.\par

\smallskip\noindent\textcolor{assistantcolor}{Assistant: Realtime-Venus-Omni.}\par
\noindent{Response to the request [23.1--26.3 s]:} \textit{``The laptop is closed now. The outer lid is black.''}\par 

\smallskip\noindent\textcolor{assistantcolor}{Assistant: AURA.}\par
\noindent{Response to the request [11.3--21.9 s]:} \textit{``The laptop's outer lid is black, matching the color of the keyboard and screen bezel, as seen when the person is handling the nut.''}\par 

\smallskip\noindent\textcolor{assistantcolor}{Assistant: Moss-live.}\par
\noindent{Unrelated speech [13.4--19.5 s]:} \textit{``Got it. I'll keep an eye on the laptop. Watching for now the moment you shut the lid, I'll tell you its color.''}\par 

\smallskip{}In this case, Realtime-Venus-Omni incorrectly reports at around 23~s that the user has closed the laptop. AURA answers the user's question as soon as the user finishes speaking, without waiting for the visual trigger event. Although Moss-live acknowledges the instruction, it gives no further response, and neither claims that the laptop has been closed nor states the color of its lid, which is the correct interaction behavior.


\end{document}